%% file: main.tex
\documentclass{article}
\usepackage{iclr2027_conference,times}
\usepackage{amsmath,amssymb,amsthm}
\usepackage{graphicx,booktabs,tabularx}
\usepackage{wrapfig}
\usepackage{microtype}
\usepackage[table]{xcolor}
\usepackage{hyperref}
\graphicspath{{figs/}}
\setcitestyle{numbers,square,citesep={,}}

\newtheorem{proposition}{Proposition}

\usepackage[normalem]{ulem}

\definecolor{linkblue}{RGB}{29,79,115}
\hypersetup{
  colorlinks=true,allcolors=linkblue,
  pdftitle={PILOT: Parallel Domain Critics for Efficient Online Multitask Reinforcement Learning across Robots},
  pdfauthor={Yuchen Wang, Jiangtao Kong, Yandong Luo, Fujie Zhang, Xiaochang Li, Junzhou Chen, Hongjue Zhao, Tianyi Zhou, Chuhang Zou, Lu Gan, Huajie Shao},
  pdfkeywords={robotics, reinforcement learning, multitask learning}
}

\title{PILOT: Parallel Domain Critics for\\
       Efficient Online Multitask\\
       Reinforcement Learning across Robots}

\author{%
  \textbf{Yuchen Wang}$^{1*}$, \textbf{Jiangtao Kong}$^{1*}$, \textbf{Yandong Luo}$^{2}$,
  \textbf{Fujie Zhang}$^{1}$, \textbf{Xiaochang Li}$^{1}$,\\[2pt]
  \textbf{Junzhou Chen}$^{1}$, \textbf{Hongjue Zhao}$^{3}$, \textbf{Tianyi Zhou}$^{4}$, \textbf{Chuhang Zou}$^{5}$,
  \textbf{Lu Gan}$^{2}$, \textbf{Huajie Shao}$^{1}$\\[6pt]
  {\small $^{1}$William \& Mary \quad $^{2}$Georgia Institute of Technology \quad
  $^{3}$University of Illinois Urbana-Champaign}\\[1pt]
  {\small $^{4}$Mohamed bin Zayed University of Artificial Intelligence (MBZUAI) \quad
  $^{5}$Meta Reality Labs}
}

\iclrfinalcopy
\begin{document}
\begingroup
  \setlength{\tabcolsep}{0pt}
  \maketitle
\endgroup
\lhead{}
\raggedbottom

\input{sec/0_abstract}
\input{sec/1_intro}
\input{sec/2_relatedwork}
\input{sec/3_prelim}
\input{sec/4_method}
\input{sec/5_evaluation}

\input{sec/6_conclude}

\pdfbookmark[1]{References}{references}
\bibliographystyle{plainnat}
\bibliography{references}

\clearpage
\appendix
\input{sec/app_theorem}
\clearpage
\input{sec/app_experimental_settings}
\end{document}

%% file: sec/0_abstract.tex
% !TEX root = main.tex
\begin{abstract}
Online multitask reinforcement learning (RL) offers a promising way to
generalist robot control. Recent methods have scaled online multitask RL to hundreds of tasks, but they still suffer from interference across heterogeneous tasks and rely on computationally expensive designs to stabilize value estimates. To address these limitations, we introduce PILOT, an efficient and stable off-policy actor-critic framework for online multitask RL across diverse robots. To tackle task interference, we propose novel Parallel Domain Critics (PDC), which group tasks by embodiment and task similarity and give each group its own critics to guide a shared actor. This design allows similar tasks to benefit from each other and avoids interference
between heterogeneous tasks, thus improving sample efficiency. To further stabilize value estimation, we introduce a lightweight task-wise isotropic Gaussian regularizer that encourages a more balanced distribution of latent features. We also provide a theoretical analysis of this regularization. We evaluate PILOT on 200 continuous-control tasks of MMBench and on a
15-task robotics benchmark spanning humanoids, quadrupeds, and a robot arm. PILOT enables stable learning across a large number of heterogeneous tasks and substantially outperforms state-of-the-art baselines in both control performance and training efficiency. Notably, it reaches the final score of the best baseline with $4.0$--$4.8\times$ fewer environment steps and $4.2$--$6.0\times$ less wall-clock time.
% Code will be publicly available upon publication.
\end{abstract}

%% file: sec/1_intro.tex
% !TEX root = ../main.tex
% Keep the teaser below the abstract on the title page.
\begingroup
\setlength{\intextsep}{2pt}
\begin{figure}[!ht]
  \centering
  \includegraphics[width=0.75\linewidth]{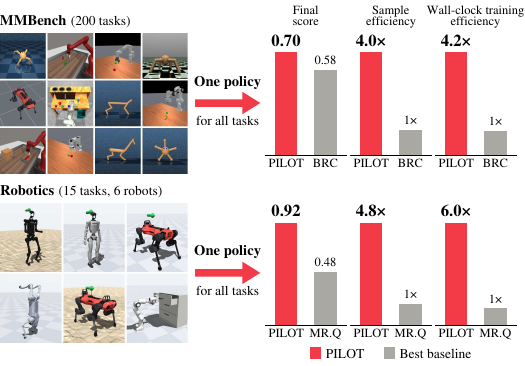}
  \setlength{\abovecaptionskip}{4pt}
  \caption{\textbf{PILOT learns one policy across diverse robotic tasks.}
    We train and evaluate PILOT on each of two large-scale online multitask RL benchmarks.
    It reaches the best baseline's final score $4.2\times$~faster on MMBench (200 tasks)
    and $6.0\times$~faster on our robotics benchmark (15 tasks, 6 robots).}
  \label{fig:teaser}
\end{figure}
\endgroup

\section{Introduction}
\label{sec:introduction}
A generalist control policy that masters many tasks and embodiments is an ambitious goal of robot learning.
Although
behavior cloning and offline reinforcement learning (RL) have made
remarkable progress toward this goal~\cite{black2024pi_0,hansen2024td},
they rely on large
pre-collected datasets that are costly to build across diverse
tasks and embodiments~\cite{hansen2026learning}.
In contrast, online RL enables a policy to
acquire new experience by learning directly from interaction~\cite{hansen2026learning, kong2026fast}.
However, learning a shared policy online using critic value estimates
across a massive number of heterogeneous robotic tasks 
poses two problems for sample-efficient and stable training. \emph{i) Task interference} reduces sample efficiency
as updates
to shared value networks for different tasks can conflict with
each other,
especially across heterogeneous tasks with different observations,
actions, and rewards~\cite{yu2020gradient}.
\emph{ii) Non-stationarity} 
makes value estimation difficult to stabilize.
As data distributions and value targets evolve during training, shared
critics must track these targets simultaneously across tasks with
different dynamics and rewards.

To address these problems, recent studies have explored online multitask RL 
through learned latent dynamics models with model rollouts~\cite{fujimoto2025towards,obando2026representation}
or online planning~\cite{hansen2026learning}. Although these approaches stabilize value estimation under non-stationarity and scale to hundreds of tasks, they still face \emph{two main limitations}.
\emph{First}, they share value networks across all tasks, leaving conflicting updates from heterogeneous domains coupled
through the same parameters and reducing sample efficiency as task diversity grows.
\emph{Second}, 
stabilizing value estimation through repeated
model rollouts for representation learning or online planning
introduces computational overhead that limits wall-clock
training efficiency.
% these approaches use learned latent dynamics models to support
% stable value estimation, but require repeated model rollouts for 
% representation learning~\cite{fujimoto2025towards,obando2026representation} or online 
% planning~\cite{hansen2026learning}, introducing computational overhead
% that limits wall-clock training efficiency.

To overcome these limitations, we propose \emph{PILOT}, an efficient and stable
off-policy actor-critic framework that combines \textbf{P}arallel domain
critics with task-wise \textbf{I}sotropic Gaussian \textbf{L}atent
regularization for \textbf{O}nline multi\textbf{T}ask RL across
diverse robots (see Fig.~\ref{fig:pdc-overview}). Building such a framework needs
to address two \emph{key challenges}: \emph{i)} 
improving sample efficiency
by reducing cross-domain interference while retaining
beneficial value sharing among related tasks,
and \emph{ii)} 
maintaining stable value estimates for every task under non-stationarity while 
keeping wall-clock training efficiency.
To address the first challenge, we propose novel
\emph{Parallel Domain Critics} (PDC). PDC groups tasks into
domains based on embodiment and task similarity and assigns
each domain its own critics. Unlike existing methods that share
critics across all tasks, PDC allows related tasks within each
domain to benefit from joint value learning while avoiding
cross-domain interference, thus improving sample efficiency.
% To keep training efficient as the number of domains grows, we
% stack the domain critics and update them in parallel.
% \kong{Beyond improving sample efficiency, PDC also supports efficient
% wall-clock training by restricting critic computation of each 
% transition to its corresponding domain.}
For the second challenge, we introduce
\emph{task-wise isotropic Gaussian regularization}, a lightweight
regularizer that pushes the features of each task toward an
isotropic Gaussian distribution, thereby balancing their
distribution across latent directions and helping the critics
track their moving value targets. Since the regularizer stabilizes 
value estimates without repeated model rollouts, it supports efficient wall-clock training. 
We also provide a theoretical analysis of why it stabilizes
multitask value estimation.
% Furthermore, we provide a theoretical
% analysis that explains why the regularization can stabilize value estimation
% in online multitask RL.

We evaluate PILOT on two large-scale online multitask RL benchmarks,
MMBench~\cite{hansen2026learning}, which contains 200 
continuous-control tasks from 10 domains, and a 15-task robotics benchmark that covers 6
embodiments, including humanoids, quadrupeds, and a robot arm.
Extensive experiments show that PILOT substantially outperforms
state-of-the-art model-based and model-free baselines in control performance, sample efficiency, and wall-clock training efficiency.
As shown in Fig.~\ref{fig:teaser}, PILOT reaches a normalized score of 0.70 on
MMBench, a 21\% relative improvement over the best baseline's
0.58, and achieves 92\% of the single-task return on the
robotics benchmark, compared with 48\% for the best baseline.
While achieving these higher final scores, PILOT requires
\textbf{$4.0$ to $4.8$ times} fewer environment steps and
\textbf{$4.2$ to $6.0$ times} less wall-clock training time to reach
the best baseline's final score on each benchmark.
Notably, at matched interaction budgets, MMBench training
on a single H100 takes 17.6 hours with PILOT versus
55.3 hours with Newt~\cite{hansen2026learning}, and the gap widens on the 15-task robotics 
benchmark, where training on a single RTX PRO 5000 takes under an hour
with PILOT versus nearly six days with Newt, a
\textbf{$149\times$ wall-clock speedup}.

\textbf{Our contributions include:} 1) We propose PILOT, 
a Parallel Domain Critics-based framework for efficient and stable online multitask RL 
across diverse robots;
% an efficient and stable off-policy actor-critic framework for online multitask RL across diverse robots by guiding a single actor with Parallel Domain Critics;
2) We introduce task-wise isotropic Gaussian regularization to
efficiently stabilize value estimation for each task and provide a
theoretical analysis of why it stabilizes multitask critic learning; and 3) We
conduct extensive experiments on 200 MMBench tasks and a 15-task
cross-embodiment robotics benchmark, showing that PILOT outperforms
existing online multitask RL methods in both control performance and sample
efficiency while remaining efficient in training wall-clock time.

%% file: sec/2_relatedwork.tex
% !TEX root = main.tex
\section{Related Work}
\label{sec:related-work}
\textbf{Sample-Efficient Online Multitask RL.}
Sample-efficient online multitask RL aims to learn a single
policy across diverse tasks through a few environment interaction. 
To enable online multitask learning, recent 
studies have explored high-capacity categorical value functions~\cite{nauman2026bigger} and learned latent dynamics models~\cite{fujimoto2025towards,obando2026representation,hansen2026learning}. Though these works scale to hundreds of tasks,
shared value networks still couple conflicting updates
from heterogeneous tasks, limiting sample efficiency~\cite{yu2020gradient}.
In contrast, PILOT proposes Parallel Domain Critics to avoid
cross-domain interference while preserving joint value learning
within domains, thereby improving sample efficiency.

\textbf{Critic Stability in Online Multitask RL.}
Studies on critic stability in single-task RL mainly focus on
critic design and representation learning. 
The former includes network
normalization~\cite{bhatt2024crossq,KimD-RSS-26,hiraoka2022dropout,nauman2024bigger,lee2025simba,pmlr-v267-lee25u}, and
distributional value learning~\cite{bellemare2017distributional,dabney2018distributional,dabney2018implicit}, while the latter includes predictive representation
learning~\cite{schwarzer2021dataefficient} and representation
regularization~\cite{pasand2026stable}. However, extending these approaches to online multitask RL
remains challenging. To stabilize value estimation in online multitask RL, recent methods have explored learned latent dynamics models with model
rollouts~\cite{fujimoto2025towards,obando2026representation}
or online planning~\cite{hansen2026learning}, but their
computational overhead limits wall-clock training efficiency.
In contrast, PILOT applies lightweight task-wise isotropic Gaussian
regularization into the latent features from batch-normalized PDC to stabilize multitask value estimation with little computational overhead.

%% file: sec/3_prelim.tex
\section{Problem Statement}
\label{sec:prelim-problem}

We consider online multitask RL across $N$ heterogeneous robotic tasks.
Each task $i$ is modeled as a discounted Markov decision
process $\mathcal M_i=(\mathcal S_i,\mathcal A_i,P_i,r_i,\gamma_i)$,
with state space $\mathcal S_i$, continuous action space
$\mathcal A_i$, dynamics $P_i$, reward function $r_i$, and
discount factor $\gamma_i$. Through online interaction, our \textit{goal} is to learn a shared policy
$\pi_\theta(a_i\mid s_i,c_i)$, conditioned on state $s_i$ and
task embedding $c_i$, that maximizes the average expected
discounted return across tasks.

% We consider online multitask reinforcement learning across $N$ robotic tasks.
% We model task $i\in\{1,\ldots,N\}$ as a discounted Markov decision process
% $\mathcal{M}_i=(\mathcal{S}_i,\mathcal{A}_i,P_i,r_i,\gamma_i)$.
% $\mathcal{S}_i$ and $\mathcal{A}_i$ are its state and continuous action
% spaces. $P_i(s'\mid s,a)$ denotes the transition dynamics,
% $r_i(s,a)$ the reward function, and
% $\gamma_i\in[0,1)$ the discount factor.
% Tasks may differ in their robots, dynamics, rewards, and action spaces. One policy acts in all tasks using states and task instructions.
% At time $t$, it receives the state $s_{i,t}$, which may consist of proprioception, images, or both.
% The task input $c_i$ is a language instruction embedding or a learned task embedding.
% The policy samples $a_{i,t}\sim\pi_\theta(\cdot\mid s_{i,t},c_i)$ in
% $\mathcal{A}_i$. The environment returns $r_i(s_{i,t},a_{i,t})$ and draws
% $s_{i,t+1}\sim P_i(\cdot\mid s_{i,t},a_{i,t})$.
% \textit{Our goal} is to learn a single policy $\pi_\theta$ that
% maximizes the average expected discounted return across all $N$
% tasks through online interaction.

%% file: sec/4_method.tex
% !TEX root = main.tex
\section{Proposed Method}
\label{sec:method}
\begin{figure}[!t]
    \centering
    \includegraphics[width=\textwidth]{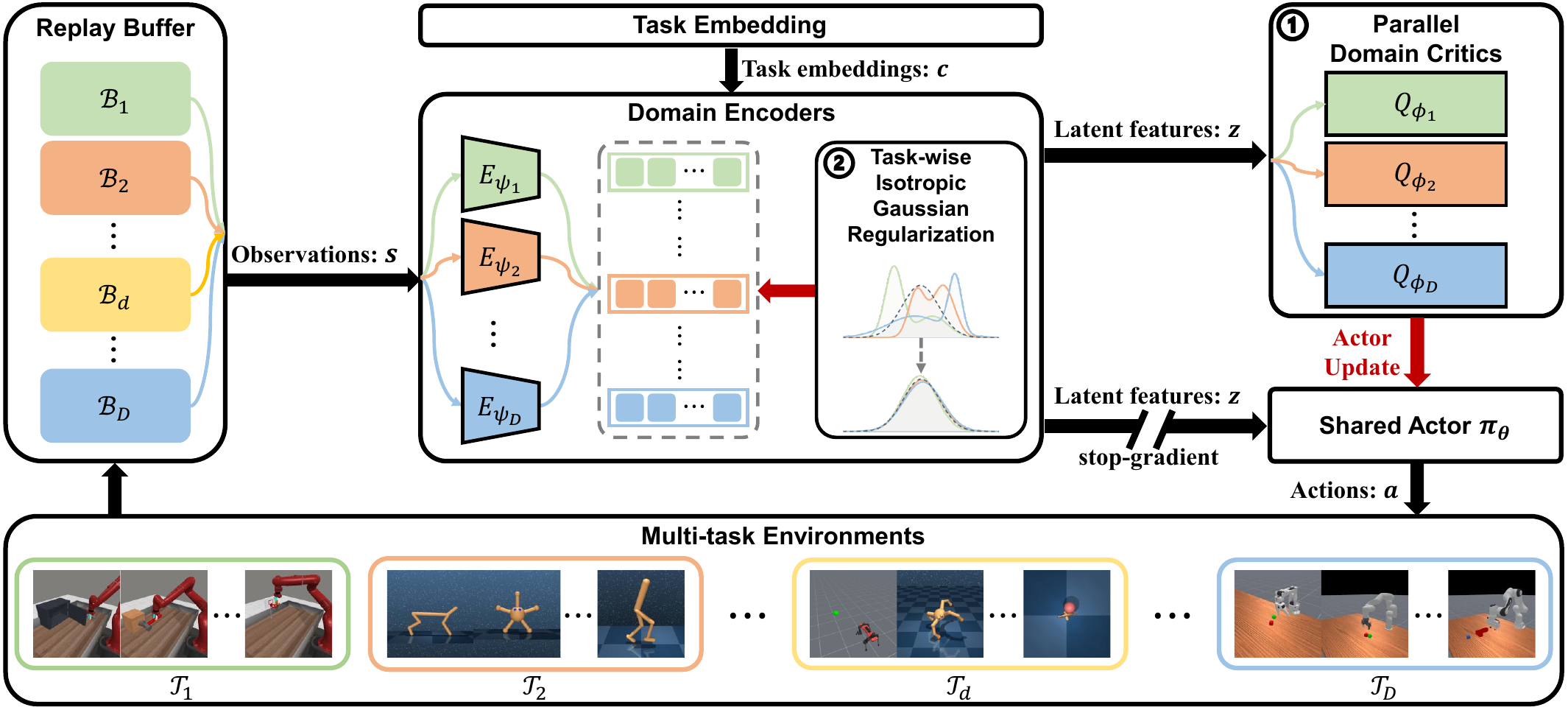}
    \let\normalsize\small
    \caption{\textbf{Overview of PILOT.} PILOT contains two core components:
    (1) Parallel domain critics improve learning
    efficiency by avoiding cross-domain interference and enabling joint
    value learning within each domain; (2) Task-wise isotropic Gaussian
    regularization stabilizes critic learning by encouraging balanced
    feature distributions for each task. All domain critics guide a
    single shared actor.}
    \label{fig:pdc-overview}
\end{figure}

\noindent\textbf{Overview of PILOT.}
To enable efficient and stable learning across a large number of
heterogeneous robotic tasks, we propose PILOT, an off-policy
actor-critic framework for online multitask RL. As shown in
Fig.~\ref{fig:pdc-overview}, PILOT integrates two core designs.
(1) \emph{Parallel Domain Critics} (PDC) improve sample efficiency
by avoiding cross-domain interference and enabling joint value
learning among similar tasks.
(2) \emph{Task-wise Isotropic Gaussian Regularization} supports
stable value estimation by encouraging a more balanced
feature distribution for each task, thereby stabilizing critic 
learning with little computational overhead.

The \emph{core idea} is to guide a single actor with stable and
accurate value estimates from individual domains. We group the
$N$ tasks into $D$ domains $\{\mathcal T_d\}_{d=1}^{D}$ based
on embodiment and task similarity. Each domain $d$ has its own
encoder $E_{\psi_d}$, which maps the state $s_i$ and task embedding
$c_i$ of task $i\in\mathcal T_d$ into a latent feature
$z_i\in\mathbb R^H$. Separate encoders avoid cross-domain
interference in representation learning and accommodate different
observation modalities.
% e.g., MLPs for states and CNNs for images.
Within each domain, we regularize features task-wise and learn
domain-specific critics to guide a shared actor.
% We detail the two core designs below.
\subsection{Parallel Domain Critics}
\label{sec:domain-critics}
% \vspace{-0.05in}
\noindent\textbf{Motivation.}
Robotic tasks differ in their observations, actions, reward
scales, and value targets. Sharing critics across all tasks causes interference between
heterogeneous tasks, while assigning separate critics to every
task prevents knowledge sharing among related tasks.
Our \emph{key insight} is that learning a generalist actor does
not require a generalist critic. We therefore assign each domain
its own critics, improving sample efficiency through joint value
learning within domains and avoiding cross-domain interference.

\noindent\textbf{Parallel domain critics for heterogeneous tasks.}
On top of its encoder, each domain uses twin critics
parameterized by $\phi_{d,q}$, where $q\in\{1,2\}$.
For task $i\in\mathcal T_d$, each critic takes $x=(z_i,a_i,c_i)$
as input and predicts probabilities $p_{\phi_{d,q},k}(x)$ over
a fixed support $\{v_k\}_{k=1}^{K}$, with expected value
$Q_{\phi_{d,q}}(x)=\sum_{k=1}^{K}v_k p_{\phi_{d,q},k}(x)$.
We adopt batch normalization and distributional value learning
to stabilize critic
optimization~\cite{bhatt2024crossq,KimD-RSS-26,bellemare2017distributional}.
Each domain trains its critics using only its own data, keeping
batch normalization statistics separate across domains.
Large, task-balanced replay batches help maintain stable
statistics and feature scales within each domain.

For wall-clock training efficiency, we stack the domain critics
and update them in parallel. Each domain receives updates
proportional to its collected transitions, maintaining the same
update-to-data (UTD) ratio across domains. Under a fixed
interaction budget and UTD ratio, the total number of domain
critic updates is independent of $D$.

% Although the domain critics are independent, updating them
% sequentially would limit wall-clock training efficiency. We therefore
% stack their parameters and compute their updates in parallel.
% The number of updates for each domain is proportional to the
% number of transitions collected by its tasks, so all domains
% use the same update-to-data ratio. Under a fixed interaction
% budget and update-to-data ratio, the total number of domain
% critic updates is independent of the number of domains $D$.

\noindent\textbf{Multitask value learning with per-task reward scaling.}
Although tasks within a domain share critics, their returns
may differ widely in scale.
To learn their return distributions over a shared support
$[-G_{\max},G_{\max}]$, we scale the reward $r$ of each task $i$
using its observed discounted returns $G_i$,
\begin{equation}
\bar r=\frac{r}{\max\bigl\{\operatorname{std}(G_i),\;
\max|G_i|/G_{\max}\bigr\}},
\label{eq:reward-scale}
\end{equation}
where $\operatorname{std}(G_i)$ and $\max|G_i|$ denote the standard
deviation and largest magnitude of the observed returns.
The first term brings returns across tasks to a similar scale,
while the second keeps the scaled observed returns within
$[-G_{\max},G_{\max}]$.
% To learn their return distributions
% over a shared support $[-G_{\max},G_{\max}]$, we scale the
% rewards of each task using its own return statistics.
% For task $i$, let $G_i$ denote the discounted returns observed
% along its rollouts. A reward $r$ of task $i$ is scaled as
% \begin{equation}
% \bar r=\frac{r}{\max\bigl\{\operatorname{std}(G_i),\;
% \max|G_i|/G_{\max}\bigr\}},
% \label{eq:reward-scale}
% \end{equation}
% where $\operatorname{std}(G_i)$ and $\max|G_i|$ are the
% standard deviation and the largest magnitude of the returns
% observed so far. The first term brings the returns of
% different tasks to a similar scale, while the second keeps
% the scaled observed returns within $[-G_{\max},G_{\max}]$.
Then, we train the domain critics using a categorical soft
update~\cite{KimD-RSS-26}. The target is an $n$-step soft return
constructed from scaled rewards and the target critic with the
smaller expected value, projected onto the categorical
support~\cite{bellemare2017distributional}.
The critics minimize the cross-entropy loss
\begin{equation}
\mathcal L_{\mathrm{TD}}^{(d)}
=\frac{1}{2}\sum_{q=1}^{2}
\mathbb E_{\xi\sim\mathcal B_d}
\left[\operatorname{CE}\!\left(\widehat p(\xi),
p_{\phi_{d,q}}(x(\xi))\right)\right]
\label{eq:domain-critic-td}
\end{equation}
where $\mathcal B_d$ is a task-balanced replay batch from
domain $d$, 
% \shao{$\xi$ is the same as Eq3?}
$\xi$ is a replay sample of task $i$, and
$\widehat p(\xi)$ denotes the projected target probabilities.

% We then train the domain critics on replay transitions from
% their tasks using a categorical soft
% update~\cite{KimD-RSS-26}. The target is an $n$-step soft
% return constructed from the scaled rewards and the target
% critic with the smaller expected value, and is projected
% onto the categorical
% support~\cite{bellemare2017distributional}.
% Let $\widehat p(\xi)$ denote the resulting target
% probabilities for transition $\xi$. The critics minimize
% the cross-entropy between their predicted probabilities
% and the target probabilities,
% \begin{equation}
% \mathcal L_{\mathrm{TD}}^{(d)}
% =\frac{1}{2}\sum_{q=1}^{2}
% \mathbb E_{\xi\sim\mathcal B_d}
% \left[\operatorname{CE}\!\left(\widehat p(\xi),
% p_{\phi_{d,q}}(\xi)\right)\right],
% \label{eq:domain-critic-td}
% \end{equation}
% where $\mathcal B_d$ is a task-balanced replay batch from
% domain $d$, and $\xi$ denotes a transition with its task
% identity.

% To further stabilize value learning within each
% domain, we augment this loss with task-wise isotropic
% Gaussian regularization, as detailed in
% Sec.~\ref{sec:task-sigreg}.

\noindent\textbf{One shared actor for all tasks.}
A single actor $\pi_\theta$ shared by all tasks uses the value
estimates of the corresponding domain critics for policy
improvement. It takes the task embedding and either the feature
or the state as input. Since actor batches mix samples from all
domains, we use layer normalization with residual connections
to maintain consistent feature scales across tasks.
The actor minimizes the SAC loss
\begin{equation}
\begin{aligned}
\mathcal L_{\pi}(\theta)
=\frac{1}{N}\sum_{i=1}^{N}
\mathbb E_{s_i,a_\theta}
\bigl[&\alpha_i\log\pi_\theta(a_\theta\mid z_i,c_i)\\
&-\min_{q\in\{1,2\}}
Q_{\phi_{d(i),q}}(z_i,a_\theta,c_i)\bigr],
\end{aligned}
\label{eq:shared-actor-loss}
\end{equation}
% where $\xi$ \shao{$\xi$ or $\xi_i$? same as Eq2? } is a replay sample of task $i$,
where $a_\theta\sim\pi_\theta(\cdot\mid z_i,c_i)$, and $d(i)$
denotes its domain. 
% We learn a separate entropy temperature
% $\alpha_i$ for each task with target entropy
% $\bar{\mathcal H}_i=\tfrac{1}{2}\dim(\mathcal A_i)
% \log(2\pi e\sigma^2)$, \shao{what is $e$?} corresponding to a Gaussian with fixed
% standard deviation $\sigma$ in each action dimension.
We learn a separate entropy temperature $\alpha_i$ for each
task with target entropy
$\bar{\mathcal H}_i=\dim(\mathcal A_i)\,
\mathcal H(\mathcal N(0,\sigma^2))$,
where $\mathcal H$ denotes differential entropy and $\sigma$
is a fixed standard deviation.

\subsection{Task-wise Isotropic Gaussian Regularization}
\label{sec:task-sigreg}
% \vspace{-0.05in}

\noindent\textbf{Motivation.}
Although PDC avoids interference across heterogeneous domains,
the critics within each domain still need to track the moving
value targets of multiple tasks under non-stationarity.
Isotropic Gaussian regularization has been shown to stabilize
learning in single-task RL~\cite{pasand2026stable}.
Our \emph{key insight} is that, in multitask RL, the critic
needs to track the moving value targets of every task, which
requires considering the feature distribution of each task
individually. We therefore introduce \emph{task-wise isotropic
Gaussian regularization} to stabilize multitask critic learning.

\noindent\textbf{Task-wise regularization for stable representations.}
We regularize each task's features using Sketched Isotropic
Gaussian Regularization (SIGReg)~\cite{pasand2026stable},
which measures how closely features follow $\mathcal N(0,I)$
through one-dimensional projections. Let $\mathcal B_i$ denote the samples of task $i$ in the replay
batch $\mathcal B_d$, and $z_{i,b}$ the feature of sample
$b\in\mathcal B_i$. We project all features onto $L$ random
unit directions $u_\ell$ and compute empirical characteristic
function $\widehat\chi_{i,\ell}$ separately for each task.
% \shao{where $M$ is used?}
We penalize its squared difference from the characteristic
function of a standard normal distribution at $M$ frequencies
$\omega_m$,
\begin{equation}
\mathcal R_i
=\frac{1}{LM}\sum_{\ell=1}^{L}\sum_{m=1}^{M}
\left|\widehat\chi_{i,\ell}(\omega_m)
-e^{-\omega_m^2/2}\right|^2,
\label{eq:task-sigreg}
\end{equation}
where $\widehat\chi_{i,\ell}(\omega)
=\tfrac{1}{|\mathcal B_i|}\sum_{b\in\mathcal B_i}
e^{\mathrm{j}\omega u_\ell^\top z_{i,b}}$
and $\mathrm{j}$ is the imaginary unit.
Each task has its own feature statistics but shares
the same isotropic Gaussian reference distribution. We then compute $\mathcal R_i$ on the features of current replay
states and add the average task-wise regularization loss to
the TD loss in Eq.~\ref{eq:domain-critic-td},
\begin{equation}
\mathcal L_{\mathrm{critic}}^{(d)}
=\mathcal L_{\mathrm{TD}}^{(d)}
+\frac{\beta}{|\mathcal T_d|}
\sum_{i\in\mathcal T_d}\mathcal R_i,
\label{eq:domain-critic-loss}
\end{equation}
where $\beta\geq0$ controls the regularization strength.
This objective jointly trains the domain encoder $E_{\psi_d}$
and its critics with lightweight task-wise regularization.

\subsection{Theoretical Analysis}
\label{sec:theory}
We analyze why task-wise isotropic Gaussian regularization
stabilizes multitask critic learning.
Within a domain, the shared critic must track moving TD targets
for all $n=|\mathcal T_d|$ tasks.
Following the linear tracking model of~\cite{pasand2026stable},
let $\mathbb E_{i,t}$ denote expectation under the replay
distribution of task $i$ at time $t$.
The critic head $w_t^\top z$ follows gradient flow with learning
rate $\eta>0$ on the task-balanced loss
$\mathcal L_t(w)=\frac1n\sum_i\mathbb E_{i,t}[(w^\top z-y_{i,t})^2]$,
where $y_{i,t}$ is the moving TD target.
Assume that each task's feature second moment
$\Sigma_i=\mathbb E_{i,t}[zz^\top]$ is constant over time and
$\bar\Sigma:=\frac1n\sum_i\Sigma_i\succ0$.
Let $\bar b_t=\frac1n\sum_i\mathbb E_{i,t}[z\,y_{i,t}]$
denote the drift term and assume
$\|\bar\Sigma^{-1/2}(\bar b_t-\bar b_s)\|_2
\leq\bar\rho|t-s|$ for $s,t\geq0$.
Define $e_t=w_t-\bar w_t^\star$, where
$\bar w_t^\star=\bar\Sigma^{-1}\bar b_t$ minimizes $\mathcal L_t$.
The tracking error of task $i$ is
$\mathcal E_i(t)=\mathbb E_{i,t}[(z^\top e_t)^2]
=e_t^\top\Sigma_i e_t$,
and the pooled tracking error is
$\bar{\mathcal E}(t)=\frac1n\sum_i\mathcal E_i(t)
=e_t^\top\bar\Sigma e_t$.

\begin{samepage}
\begin{proposition}
\label{prop:shared_tracking}
For $t\geq0$, the pooled tracking error satisfies
\begin{equation}
\label{eq:pooled error}
    \bar{\mathcal E}(t)\leq B(t)
:= e^{-2\eta\lambda_{\min}(\bar\Sigma) t}\bar{\mathcal E}(0)
  +\frac{\bar\rho^2}{4\eta^2\lambda^2_{\min}(\bar\Sigma)},
\end{equation}
and the tracking error on task $i$ satisfies
\begin{equation}
\label{eq:task error}
    \mathcal E_i(t)\leq U_i(t):=
    \min\!\left\{n,\frac{\lambda_{\max}(\Sigma_i)}
    {\lambda_{\min}(\bar\Sigma)}\right\} B(t).
\end{equation}
\end{proposition}
\end{samepage}

For a fixed initial error and drift bound,
Eq.~(\ref{eq:pooled error}) shows that a larger
$\lambda_{\min}(\bar\Sigma)$ tightens the pooled tracking error
bound. For fixed $\bar\Sigma$ and $B(t)$,
Eq.~(\ref{eq:task error}) shows that \textit{a smaller
$\lambda_{\max}(\Sigma_i)$ can tighten the tracking error
bound for task $i$.} Furthermore, we have the following result:

\begin{proposition}
\label{prop:shared_minimax}
Fix the overall feature spread at
$\operatorname{tr}(\bar\Sigma)=C$.
For a given initial pooled error $\bar{\mathcal E}(0)$ and
drift bound $\bar\rho>0$, the smallest worst-task error bound is
\begin{equation}
\min_{\substack{\Sigma_1,\ldots,\Sigma_n\succeq0,\\
                 \operatorname{tr}(\bar\Sigma)=C}}
\max_i \; U_i(t)
=
e^{-2\eta\frac{C}{H}t}\bar{\mathcal E}(0)
+\frac{\bar\rho^2}{4\eta^2(C/H)^2},
\label{eq:shared-minimax}
\end{equation}
for every $t>0$ and $C>0$.
The minimum is attained if and only if
$\Sigma_i=\frac{C}{H}I_H$ for every task $i$,
where $H$ is the feature dimension.
\end{proposition}

Proposition~\ref{prop:shared_minimax} shows that
\textit{the worst-task tracking error bound is minimized when
all tasks have the same isotropic feature second moment.}
The standard Gaussian used in Eq. (\ref{eq:task-sigreg}) is a simple choice of reference distribution with this property. The full proofs of Propositions~\ref{prop:shared_tracking},~\ref{prop:shared_minimax} will be provided in Appendix~\ref{app:pdc_proofs}.

%% file: sec/5_evaluation.tex
\section{Experiments}
\label{sec:experiments}

We evaluate PILOT in terms of \textbf{(1) control performance and efficiency}:
whether a single online RL agent can learn hundreds of distinct tasks,
and how PILOT compares with strong baselines in task control performance, sample
efficiency, and wall-clock training efficiency; and \textbf{(2) ablations}: the
roles of Parallel Domain
Critics and task-wise isotropic Gaussian regularization in efficiency and training stability.

%%%%%%%%%%%%%%%%%%%%% recover when the experiments is done%%%%%%%%%%%%%%%%%%%%% 
% \noindent\textbf{Planned evaluations in Stage 2.}
% We will further evaluate: \emph{(i)}
% model-size scaling ability, where we compare the
% performance and wall-clock training efficiency of PILOT and the baselines at
% equal, progressively larger model sizes;
% \emph{(ii)} joint multitask training across locomotion and manipulation tasks with multimodal inputs (vision and state); \emph{(iii)} few-shot adaptation to unseen tasks or embodiments;
% and \emph{(iv)} \textbf{zero-shot real-world deployment across
% embodiments}.
%%%%%%%%%%%%%%%%%%%%%%%%%%%%%%%%%%%%%%%%%%%%%%%%%%%%%%%%%%%%%%% 

\noindent\textbf{Benchmarks.} We evaluate PILOT on two large-scale online multitask RL
benchmarks. \emph{(i)} MMBench~\cite{hansen2026learning} contains 200
continuous-control tasks from 10 domains, spanning locomotion,
manipulation, navigation, and arcade games, with diverse
embodiments. \emph{(ii)} We construct
a 15-task robotics benchmark from Isaac
Lab~\cite{mittal2025isaac,KimD-RSS-26} and MuJoCo
Playground~\cite{zakka2025mujoco}, covering 6 embodiments
(two humanoids, three quadrupeds, and a robot arm) and tasks
including rough-terrain walking, fall recovery, handstands,
and object manipulation. 
% Details will be provided in \textcolor{blue}{stage 2}.
% ~\ref{app:exp-details}

\noindent\textbf{Baselines.} We compare PILOT with state-of-the-art
online multitask RL methods: the model-based RL method
(1) \textit{Newt}~\cite{hansen2026learning} and three model-free methods:
(2) \textit{FastTD3}~\cite{seo2025fasttd3} in Newt's multitask setup,
(3) \textit{BRC}~\cite{nauman2026bigger}, and
(4) \textit{MR.Q}~\cite{fujimoto2025towards,obando2026representation}. All methods
learn online from scratch.

\noindent\textbf{Implementation Details.}
Baselines follow the default settings of prior
work~\cite{hansen2026learning,obando2026representation}.
For a fair comparison, all methods use the same number of parallel
environments, replay buffer size, and update-to-data (UTD) ratio
(MMBench: 200, 30M, and $15/200$; robotics: $15\times512$,
10M, and $1/512$).
PILOT uses 12 and 5 critic domains, respectively, with
$\beta=0.2$ and a critic batch size of 2048 on both benchmarks.
Details of the critic domain assignments are provided in Appendix~\ref{app:exp-details}.
We report the normalized score averaged over all tasks.
On MMBench, we use the benchmark's predefined task scores,
following~\cite{hansen2026learning,obando2026representation}.
On the robotics benchmark, we normalize each method's return
on each task by that of a single-task PILOT agent trained
on the same task for 50M steps.

% We report the normalized score averaged over all
% tasks. On MMBench, we use the predefined score of each task,
% following~\cite{hansen2026learning,obando2026representation}. On the
% robotics benchmark, we divide the return of each task by that of a
% single-task PILOT agent trained for 50M steps. 
% Additional details are
% provided in Appendix~\ref{app:exp-details}.

\begingroup
\setlength{\textfloatsep}{15pt plus 2pt minus 2pt}
\subsection{Main Results}

\begin{figure}[!ht]
    \centering
    \includegraphics[width=\textwidth]{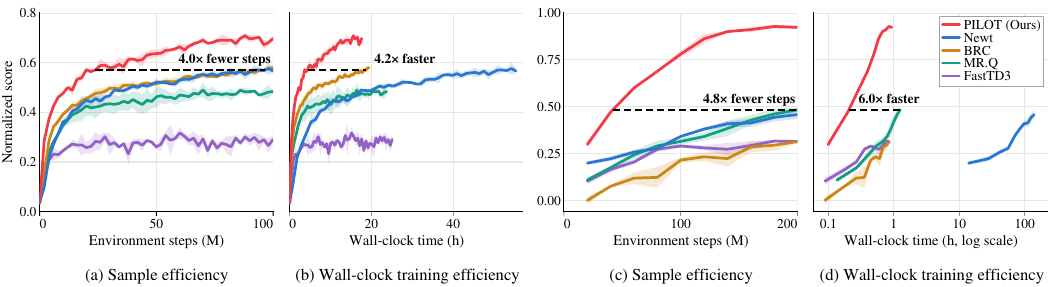}
    \let\normalsize\small
    \caption{\textbf{Comparison with state-of-the-art methods. }
    (a, b) MMBench with 200 tasks; (c, d) the 15-task robotics
    benchmark. (a, c) plot the normalized score against environment
    steps, and (b, d) against wall-clock time on one GPU (log scale in
    d). Lines and bands show the mean and standard deviation over three
    seeds. Dashed lines mark the final score of the best baseline, and
    the labels show how much sooner PILOT reaches it.}
    \label{fig:main-results}
\end{figure}

\begin{samepage}
\noindent\textbf{Control Performance.}
Fig.~\ref{fig:main-results} compares PILOT with state-of-the-art baselines. PILOT achieves the best
control performance on both benchmarks. On MMBench, it reaches
a normalized score of 0.70 over 200 tasks, compared with 0.58
for BRC and 0.57 for Newt, the two strongest baselines
(Fig.~\ref{fig:main-results}(a)). The advantage is especially
large on high-dimensional, heterogeneous robotic tasks. On the
robotics benchmark, PILOT reaches a normalized score of 0.92,
i.e., 92\% of the single-task return, while the best baseline,
MR.Q, reaches 0.48 (Fig.~\ref{fig:main-results}(c)).

\end{samepage}
\noindent\textbf{Sample Efficiency and Wall-clock Training Efficiency.}
Besides control performance, PILOT
requires substantially fewer environment steps and less
wall-clock training time.
As shown by dashed lines in Fig.~\ref{fig:main-results}(a),~(c), PILOT reaches the final score of the best baseline with
$4.0\times$ fewer environment steps on MMBench and $4.8\times$
fewer steps on the robotics benchmark. PILOT is also efficient in wall-clock training time
(Fig.~\ref{fig:main-results}(b), ~(d)).
On MMBench, 100M steps take only 17.6 hours on one GPU,
$3.1\times$ faster than Newt (55.3 hours). On robotics
benchmark, 200M steps take only 56 minutes, compared with
139 hours for Newt, which relies on expensive online planning.
Combined with its sample efficiency, PILOT reaches the best
baseline's final score $4.2\times$ faster on MMBench and
$6.0\times$ faster on the robotics benchmark. These gains reflect two complementary designs.
Parallel domain critics improve sample efficiency through
joint value learning without cross-domain interference.
Lightweight task-wise isotropic Gaussian regularization and
parallel critic updates enable stable value estimation and
efficient wall-clock training.

% These gains reflect two complementary designs.
% Parallel domain critics improve sample efficiency by avoiding
% cross-domain interference and enabling joint value learning
% among related tasks. Lightweight task-wise isotropic Gaussian
% regularization stabilizes value estimation without repeated
% model rollouts, while parallel critic updates further improve
% wall-clock training efficiency.
\setlength{\intextsep}{8pt}
\setlength{\columnsep}{8pt}
\setlength{\abovecaptionskip}{4pt}
\subsection{Ablation Studies}\label{app:ablation}
\begin{wrapfigure}[17]{r}{0.425\linewidth}
    \vspace{-\intextsep}
    \centering
    \includegraphics[width=\linewidth]{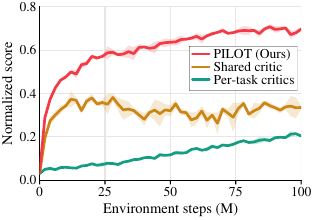}\par
    \let\normalsize\small
    \caption{\textbf{Effect of Parallel Domain Critics} on MMBench. The shared critic matches PILOT's total critic parameter count, while each per-task critic
    matches one domain critic in size. Lines and bands show the
    mean and standard deviation over three seeds.}
    \label{fig:ablation-pdc}
\end{wrapfigure}
We conduct ablation studies on MMBench to examine the effects of
PDC on sample efficiency and task-wise isotropic
Gaussian regularization on training stability. To reduce noise,
we average all scores over the last five evaluations.

\noindent\textbf{Effect of Parallel Domain Critics.}
Fig.~\ref{fig:ablation-pdc} compares PILOT against two alternatives on
MMBench at the same UTD ratio: a single \emph{shared critic}
with the same total parameter count as PILOT, and \emph{per-task
critics}, each matching the size of one domain critic. The shared critic plateaus after roughly
20M steps and ends at 0.33. Given the same parameter count,
this gap suggests interference across heterogeneous embodiments
rather than insufficient network capacity. Per-task critics avoid
such interference but reach only 0.20, as each critic cannot share
knowledge across related tasks and receives fewer gradient
updates under the same total update budget. In contrast, PILOT enables joint value learning
within domains while avoiding cross-domain interference,
achieving better control performance under the same training budget.

\begin{figure}[!ht]
    \centering
    \includegraphics[width=\textwidth]{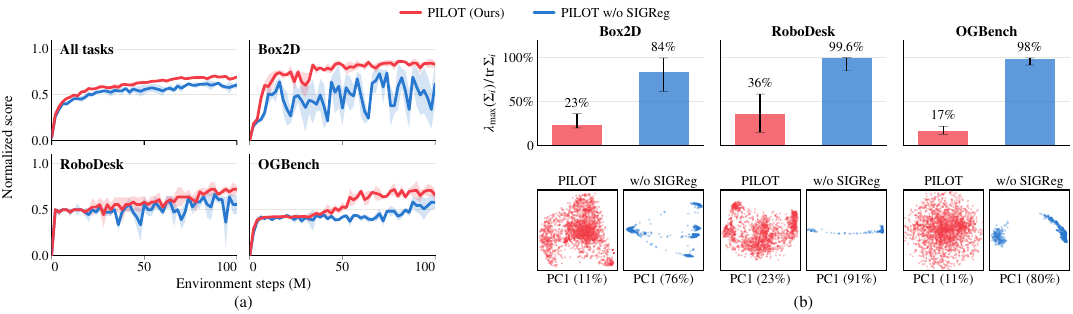}
    \let\normalsize\small
    \caption{\textbf{Effect of task-wise isotropic Gaussian regularization.} (a) Normalized score
    on all 200 tasks and on three domains (mean and standard deviation
    over three seeds). (b) Features $z$ of the same domains after 100M
    steps. \emph{Top:} share of $\operatorname{tr}\Sigma_i$ carried by
    the largest eigenvalue of each task's second moment $\Sigma_i$
    (\textbf{the lower the better}); bars show the median over the tasks
    of a domain, and error bars the range.
    \emph{Bottom:} PCA of the features of all tasks of the domain.}
    \label{fig:ablation-sigreg}
\end{figure}

\noindent\textbf{Effect of Task-wise Isotropic Gaussian Regularization.}
We remove SIGReg from PILOT while keeping all other settings unchanged.
As shown in Fig.~\ref{fig:ablation-sigreg}(a), SIGReg improves both
training stability and control performance. Without it, performance
variability across seeds increases, with the overall average 95\% confidence
interval widening from $\pm0.040$ to $\pm0.089$. 
% and from $\pm0.13$ to $\pm0.43$ on Box2D. 
The 200-task average score also
drops from 0.69 to 0.59, with large drops on the three domains: Box2D (0.83 to 0.50), RoboDesk (0.71 to 0.54), and
OGBench (0.69 to 0.55). Fig.~\ref{fig:ablation-sigreg}(b) shows how SIGReg affects
feature distributions. The top row reports the ratio of the
largest eigenvalue $\lambda_{\max}(\Sigma_i)$ to the trace
$\operatorname{tr}\Sigma_i$ for each task. A lower ratio indicates less feature concentration along a single
direction. 
With SIGReg, the median ratios across the three domains
drop from 84\%--99.6\% to 17\%--36\%. The ratio decreases in all
200 tasks, with its median falling from 93\% to 22\%.
The PCA results in the bottom row of Fig.~\ref{fig:ablation-sigreg}(b)
show a similar trend. With SIGReg, the features spread more evenly
across latent directions, and the variance explained by PC1 drops
from 76\%--91\% to 11\%--23\%. These results suggest that SIGReg
improves feature isotropy for individual tasks, consistent with
Proposition~\ref{prop:shared_minimax}.
\par
\endgroup
% PILOT is also more compute- and parameter-efficient than both
% alternatives. Under the same update-to-data ratio, each critic update
% in PILOT modifies only one domain critic ($1/D$ of the critic
% parameters, with $D=12$) instead of the entire shared critic. Compared
% with per-task critics, PILOT uses 12 critics rather than 200, reducing
% critic parameters by roughly $17\times$.

%%%%%%%%%%%%%% stage 2 %%%%%%%%%%%%%%
% \subsection{Hyperparameter Selection}
% \yuchen{stage 2}
% We study how the batch size, the replay-buffer size, and the
% regularization weight $\beta$ in Eq.~\ref{eq:domain-critic-loss}
% affect performance.

%% file: sec/6_conclude.tex
% !TEX root = main.tex
\section{Conclusion}
\label{sec:conclusion}
This work has shown that learning a generalist robot policy does not require
a shared critic across all tasks. By learning values within domains
and stabilizing each task's features, PILOT enables efficient and
stable learning across diverse robots.
On both benchmarks, PILOT outperforms state-of-the-art
baselines in control performance, sample efficiency, and
wall-clock training efficiency.
% On both benchmarks, PILOT
% achieves superior control performance and matches the best baseline's
% final score with $4.0$--$4.8\times$ fewer environment steps and
% $4.2$--$6.0\times$ less wall-clock time.
% \yuchen{remove in stage 1}
\newpage

%% file: sec/app_theorem.tex
% !TEX root = ../main.tex
\section{Proofs of the Theoretical Results}
\label{app:pdc_proofs}

In this section, we provide detailed proofs of Propositions~\ref{prop:shared_tracking} and \ref{prop:shared_minimax} in Section~\ref{sec:theory}. The relevant notation remains consistent with the description in Section~\ref{sec:theory}.

\begin{proof}[Proof of Proposition~\ref{prop:shared_tracking}]

Since $\mathcal L_t(w)=\frac1n\sum_{j=1}^n\mathbb E_{j,t}[(w^\top z-y_{j,t})^2]$, $\nabla\mathcal L_t(w)=2(\bar\Sigma w-\bar b_t)$. Under continuous-time gradient flow with learning rate $\eta$, the shared critic head satisfies
\begin{equation}
\label{eq:app-critic-gradient-flow}
\begin{aligned}
\dot w_t&=-\eta\nabla_w\mathcal L_t(w_t)=-2\eta(\bar\Sigma w_t-\bar b_t)\\
&=-2\eta\bar\Sigma(w_t-\bar w_t^\star)=-2\eta\bar\Sigma e_t,
\end{aligned}
\end{equation}
where the second line uses $\bar b_t=\bar\Sigma\bar w_t^\star$ and $e_t=w_t-\bar w_t^\star$. The drift assumption implies that $\bar\Sigma^{-1/2}\bar b_t$ is Lipschitz, with $\|\bar\Sigma^{-1/2}\dot{\bar b}_t\|_2\leq\bar\rho$ almost everywhere. Since $\bar\Sigma$ is constant, differentiating $e_t=w_t-\bar\Sigma^{-1}\bar b_t$ gives $\dot e_t=-2\eta\bar\Sigma e_t-\bar\Sigma^{-1}\dot{\bar b}_t$ almost everywhere. Recall that $\bar{\mathcal E}(t)=e_t^\top\bar\Sigma e_t$. Hence
\begin{equation}
\label{eq:app-pooled-error-derivative}
\begin{aligned}
\dot{\bar{\mathcal E}}(t)&=2e_t^\top\bar\Sigma\dot e_t\\
&=-4\eta\|\bar\Sigma e_t\|_2^2-2e_t^\top\dot{\bar b}_t.
\end{aligned}
\end{equation}
The inequality $\bar\Sigma^2\succeq\lambda_{\min}(\bar\Sigma)\bar\Sigma$ gives $\|\bar\Sigma e_t\|_2^2\geq\lambda_{\min}(\bar\Sigma)\bar{\mathcal E}(t)$. By the Cauchy--Schwarz inequality and the drift bound,
\begin{equation}
\label{eq:app-drift-inner-product}
\begin{aligned}
|e_t^\top\dot{\bar b}_t|&\leq\|\bar\Sigma^{1/2}e_t\|_2\,\|\bar\Sigma^{-1/2}\dot{\bar b}_t\|_2\\
&\leq\bar\rho\sqrt{\bar{\mathcal E}(t)}.
\end{aligned}
\end{equation}
Combining these two bounds gives
\begin{equation}
\label{eq:app-pooled-error-inequality}
\begin{aligned}
\dot{\bar{\mathcal E}}(t)&\leq-4\eta\lambda_{\min}(\bar\Sigma)\bar{\mathcal E}(t)+2\bar\rho\sqrt{\bar{\mathcal E}(t)}\\
&\leq-2\eta\lambda_{\min}(\bar\Sigma)\bar{\mathcal E}(t)+\frac{\bar\rho^2}{2\eta\lambda_{\min}(\bar\Sigma)},
\end{aligned}
\end{equation}
where the second line applies Young's inequality $2ab\leq\varepsilon a^2+b^2/\varepsilon$ to the drift term $2\bar\rho\sqrt{\bar{\mathcal E}(t)}$. Taking $a=\sqrt{\bar{\mathcal E}(t)}$, $b=\bar\rho$, and $\varepsilon=2\eta\lambda_{\min}(\bar\Sigma)$ makes $\varepsilon a^2$ cancel half of the negative term in the first line.

At time $s$, move $2\eta\lambda_{\min}(\bar\Sigma)\bar{\mathcal E}(s)$ to the left in Eq.~(\ref{eq:app-pooled-error-inequality}) and multiply both sides by $e^{2\eta\lambda_{\min}(\bar\Sigma)s}$. By the product rule, the left-hand side is now $\frac{d}{ds}\bigl(e^{2\eta\lambda_{\min}(\bar\Sigma)s}\bar{\mathcal E}(s)\bigr)$. Integrating from $0$ to $t$ gives
\begin{equation}
\label{eq:app-integrated-pooled-error}
\begin{aligned}
\bar{\mathcal E}(t)&\leq e^{-2\eta\lambda_{\min}(\bar\Sigma)t}\bar{\mathcal E}(0)\\
&+\frac{\bar\rho^2}{2\eta\lambda_{\min}(\bar\Sigma)}\int_0^t e^{-2\eta\lambda_{\min}(\bar\Sigma)(t-s)}\,ds\\
&=e^{-2\eta\lambda_{\min}(\bar\Sigma)t}\bar{\mathcal E}(0)+\frac{\bigl(1-e^{-2\eta\lambda_{\min}(\bar\Sigma)t}\bigr)\bar\rho^2}{4\eta^2\lambda_{\min}^2(\bar\Sigma)},
\end{aligned}
\end{equation}
where the equality follows by evaluating the integral. Fix $t$, $\eta$, $\bar{\mathcal E}(0)$, and $\bar\rho$. In the integral form of Eq.~(\ref{eq:app-integrated-pooled-error}), the initial-error term, the integrand, and its nonnegative prefactor are all nonincreasing in $\lambda_{\min}(\bar\Sigma)$. Hence the bound is nonincreasing in $\lambda_{\min}(\bar\Sigma)$, and strictly decreasing when $t>0$ and $\bar\rho>0$. For a simpler expression, we bound $1-e^{-2\eta\lambda_{\min}(\bar\Sigma)t}$ by $1$ in the last line of Eq.~(\ref{eq:app-integrated-pooled-error}). This gives $B(t)$ in Eq.~(\ref{eq:pooled error}).

\begin{samepage}
Fix a task $i$. For any vector $v$, $v^\top\Sigma_j v=\mathbb E_{j,t}[(v^\top z)^2]\geq0$. Thus $n\bar\Sigma-\Sigma_i=\sum_{j\ne i}\Sigma_j\succeq0$. The resulting matrix inequality and its quadratic form at $e_t$ give
\begin{equation}
\label{eq:app-task-count-bound}
\begin{aligned}
\Sigma_i&\preceq n\bar\Sigma,\\
\mathcal E_i(t)&\leq n\bar{\mathcal E}(t).
\end{aligned}
\end{equation}
On the other hand, $\bar\Sigma\succeq\lambda_{\min}(\bar\Sigma)I_H$. Applying this bound to $\Sigma_i\preceq\lambda_{\max}(\Sigma_i)I_H$ and taking the same quadratic form gives
\begin{equation}
\label{eq:app-task-moment-comparison}
\begin{aligned}
\Sigma_i&\preceq\lambda_{\max}(\Sigma_i)I_H\preceq\frac{\lambda_{\max}(\Sigma_i)}{\lambda_{\min}(\bar\Sigma)}\bar\Sigma,\\
\mathcal E_i(t)&\leq\frac{\lambda_{\max}(\Sigma_i)}{\lambda_{\min}(\bar\Sigma)}\bar{\mathcal E}(t).
\end{aligned}
\end{equation}
Since Eqs.~(\ref{eq:app-task-count-bound}) and~(\ref{eq:app-task-moment-comparison}) both hold for task $i$, taking the smaller upper bound gives
\begin{equation}
\label{eq:app-task-pooled-error}
\mathcal E_i(t)\leq\min\!\left\{n,\frac{\lambda_{\max}(\Sigma_i)}{\lambda_{\min}(\bar\Sigma)}\right\}\bar{\mathcal E}(t).
\end{equation}
Combining this inequality with Eq.~(\ref{eq:pooled error}) gives Eq.~(\ref{eq:task error}).
\end{samepage}
\end{proof}

\begin{proof}[Proof of Proposition~\ref{prop:shared_minimax}]

By the trace constraint, the mean eigenvalue of $\bar\Sigma$ is $C/H$. Hence $\lambda_{\min}(\bar\Sigma)\leq C/H$, with equality if and only if $\bar\Sigma=(C/H)I_H$. Since $\bar\rho>0$, the bound $B(t)$ in Eq.~(\ref{eq:pooled error}) is strictly decreasing in $\lambda_{\min}(\bar\Sigma)$. Therefore,
\begin{equation}
\label{eq:app-pooled-bound-minimum}
B(t)\geq e^{-2\eta(C/H)t}\bar{\mathcal E}(0)+\frac{\bar\rho^2}{4\eta^2(C/H)^2},
\end{equation}
with equality if and only if $\bar\Sigma=(C/H)I_H$.

For each task $i$, Eqs.~(\ref{eq:app-task-count-bound}) and~(\ref{eq:app-task-moment-comparison}) bound $\Sigma_i$ by two multiples of $\bar\Sigma$. By Eq.~(\ref{eq:task error}), the smaller coefficient times $B(t)$ equals $U_i(t)$, so $B(t)\Sigma_i\preceq U_i(t)\bar\Sigma$. Averaging over tasks gives
\begin{equation}
\label{eq:app-average-task-bound}
B(t)\bar\Sigma\preceq\left(\frac1n\sum_{i=1}^n U_i(t)\right)\bar\Sigma\preceq\left(\max_i U_i(t)\right)\bar\Sigma.
\end{equation}
Since $\bar\Sigma\succ0$, it follows that $\max_i U_i(t)\geq B(t)$. Thus the lower bound on $B(t)$ also holds for the worst-task bound.

If $\Sigma_i=(C/H)I_H$ for every $i$, then $\bar\Sigma=(C/H)I_H$ and Eq.~(\ref{eq:task error}) gives $U_i(t)=B(t)$ for every $i$. Hence this choice attains the minimum in Eq.~(\ref{eq:shared-minimax}). Conversely, equality requires both $\bar\Sigma=(C/H)I_H$ and $\max_i U_i(t)=B(t)$. Using $B(t)>0$ in $B(t)\Sigma_i\preceq U_i(t)\bar\Sigma$ then gives $\Sigma_i\preceq\bar\Sigma$ for every $i$. Since the positive semidefinite matrices $\bar\Sigma-\Sigma_i$ sum to zero, each is zero. Thus $\Sigma_i=(C/H)I_H$ for every task $i$.
\end{proof}

%% file: sec/app_experimental_settings.tex
% !TEX root = ../main.tex
\section{Experimental Details}
\label{app:exp-details}

\subsection{Critic Domains}
\label{app:domains}
PILOT groups tasks into critic domains based on embodiment morphology and task similarity.
Table~\ref{tab:critic-domains} details the domain partitioning for both MMBench (panel~a) and the 15-task robotics benchmark (panel~b).

\begin{table}[!htbp]
\centering
\caption{\textbf{Critic domain partitioning for PILOT across evaluation benchmarks.}
Numbers in parentheses denote task counts per source benchmark.
Obs.\ and Act.\ denote actor observation and action dimensions, respectively.}
\label{tab:critic-domains}
\label{tab:mmbench-domains}
\label{tab:robot-domains}
\small
\setlength{\tabcolsep}{3.5pt}
\renewcommand{\arraystretch}{1.36}
\newcolumntype{L}[1]{>{\raggedright\arraybackslash}p{#1}}
\newcolumntype{Y}{>{\raggedright\arraybackslash}X}

\bigskip
\noindent\textcolor{linkblue}{\textbf{(a) MMBench}}\hfill
200 continuous-control tasks across 10 source benchmarks\par
\smallskip
\begin{tabularx}{\linewidth}{L{56pt}cYY}
\toprule
\rowcolor{linkblue!9}
\textbf{Critic domain} & \textbf{Tasks} & \textbf{Source benchmarks} & \textbf{Embodiments} \\
\midrule
Legged-2D     & 20 & DMControl~(6), DMControl-Ext~(12), ManiSkill~(2) & Planar walker, cheetah, hopper, jumper, spinner, giraffe \\
Quadruped-3D  & 6  & DMControl~(3), ManiSkill~(3) & Quadruped, ant, ANYmal, fish \\
Balance       & 16 & DMControl~(6), DMControl-Ext~(1), ManiSkill~(4), PyGame~(5) & Cartpole, pendulum, acrobot \\
Reach-2D      & 9  & DMControl~(6), DMControl-Ext~(3) & Reacher, finger, ball-in-cup \\
Meta-World    & 49 & Meta-World~(49) & Sawyer arm \\
ManiSkill-Arm & 27 & ManiSkill~(27) & Franka, xArm6, and SO100 arms \\
RoboDesk      & 6  & RoboDesk~(6) & Franka arm \\
OGBench       & 12 & OGBench~(12) & Point mass and ant in mazes \\
Box2D         & 8  & Box2D~(8) & Bipedal walker, lunar lander \\
Arcade        & 14 & PyGame~(14) & 2D arcade games \\
Atari         & 27 & Atari~(27) & Atari games \\
MuJoCo        & 6  & MuJoCo~(6) & Ant, half-cheetah, hopper, walker, reacher, inverted pendulum \\
\midrule
\textbf{Total} & \textbf{200} & \multicolumn{2}{l}{10 source benchmarks} \\
\bottomrule
\end{tabularx}

\bigskip
\noindent\textcolor{linkblue}{\textbf{(b) Robotics benchmark}}\hfill
15 tasks across 6 robot platforms\par
\smallskip
\begin{tabularx}{\linewidth}{L{56pt}cL{54pt}YL{44pt}cc}
\toprule
\rowcolor{linkblue!9}
\textbf{Critic domain} & \textbf{Tasks} & \textbf{Robots} & \textbf{Task descriptions} & \textbf{Simulator} & \textbf{Obs.} & \textbf{Act.} \\
\midrule
Go2    & 5 & Unitree Go2 (quadruped)      & Walking on flat and rough~terrain, fall recovery, handstand, footstand & MuJoCo Playground & 42--49 & 12 \\
\addlinespace[3pt]
ANYmal & 4 & ANYmal-C/D (quadrupeds)      & Velocity tracking on flat~and~rough~terrain, for each robot & Isaac Lab & 48 / 235 & 12 \\
\addlinespace[3pt]
H1     & 2 & Unitree H1 (humanoid)        & Velocity tracking on flat~and~rough~terrain & Isaac Lab & 69 / 256 & 19 \\
\addlinespace[3pt]
G1     & 2 & Unitree G1 (humanoid)        & Velocity tracking on flat~and~rough~terrain & Isaac Lab & 99 / 99 & 29 \\
\addlinespace[3pt]
Franka & 2 & Franka Panda (arm)           & Lifting a cube, opening a drawer & Isaac Lab & 36 / 31 & 8 \\
\midrule
\textbf{Total} & \textbf{15} & \multicolumn{5}{l}{6 robots} \\
\bottomrule
\end{tabularx}
\end{table}